\documentclass[10pt,twocolumn,letterpaper]{article}

\ifdefined\pdfminorversion
\fi
\ifdefined\pdfsuppressptexinfo
\fi
\ifdefined\pdfinfoomitdate
\fi
\ifdefined\pdftrailerid
    \pdftrailerid{}
\fi
\ifdefined\pdfomitinfodict
\fi

\usepackage[pagenumbers]{cvpr}

\usepackage{algorithm}
\usepackage{algpseudocode}
\usepackage{bm}
\usepackage{colortbl}
\usepackage{balance}

\DeclareMathOperator*{\argmin}{arg\,min}
\DeclareMathOperator*{\argmax}{arg\,max}
\AtBeginDocument{\crefname{algorithm}{Alg.}{Algs.}}

\definecolor{linkblue}{rgb}{0.21,0.49,0.74}
\usepackage[breaklinks,colorlinks,allcolors=linkblue]{hyperref}
\hypersetup{pdfauthor={},pdftitle={},pdfsubject={},pdfkeywords={},pdfcreator={},pdfproducer={}}

\newcommand{\method}{AIMS-VLA}
\newcommand{\pizero}{$\pi_{0.5}$}

\newcommand{\bx}{\mathbf{x}}
\newcommand{\bs}{\mathbf{s}}
\newcommand{\bc}{\mathbf{c}}
\newcommand{\bB}{\mathbf{B}}
\newcommand{\bA}{\mathbf{A}}
\newcommand{\bo}{\mathbf{o}}
\newcommand{\bh}{\mathbf{h}}
\newcommand{\bq}{\mathbf{q}}

\newcommand{\bp}{\mathbf{p}}
\newcommand{\beps}{\bm{\epsilon}}
\newcommand{\bbeta}{\bm{\beta}}
\newcommand{\cD}{\mathcal{D}}
\newcommand{\cO}{\mathcal{O}}
\newcommand{\cX}{\mathcal{X}}

\title{From a Few Demos to the Whole Table:\\
Active Noise Maps for Spatial Generalization of VLA Policies}

\author{
Jiurun Song\quad Chang Liu\quad Davood Soleymanzadeh\quad
Minghui Zheng\textsuperscript{*}\quad Xiao Liang\textsuperscript{*}\\
Texas A\&M University\\
{\ttfamily\small \{jiurun\_song, changliu.chris, davoodso, mhzheng, xliang\}@tamu.edu}\\[-1pt]
{\small\projectstatement}
}

\newcommand{\projecturl}{https://9r-song.github.io/aims-vla/}
\newcommand{\projectstatement}{\ifdefempty{\projecturl}{Project page: \texttt{[URL]}}{Project page: \expandafter\url\expandafter{\projecturl}}}
\definecolor{RankFirst}{HTML}{FCE9E9}
\definecolor{RankSecond}{HTML}{FFF0E5}
\definecolor{RankThird}{HTML}{FFF9E8}
\newcommand{\First}[1]{\cellcolor{RankFirst}#1}
\newcommand{\Second}[1]{\cellcolor{RankSecond}#1}
\newcommand{\Third}[1]{\cellcolor{RankThird}#1}
\renewcommand{\topfraction}{0.90}

\makeatletter
\patchcmd{\@maketitle}{\vspace*{12pt}}{\vspace*{0pt}}{}{}
\patchcmd{\@maketitle}{\vspace*{24pt}}{\vspace*{6pt}}{}{}
\patchcmd{\@maketitle}{\vskip .375in}{\vskip 0pt}{}{}
\patchcmd{\@maketitle}{\vskip .5em}{\vskip 0pt}{}{}
\makeatother

\begin{document}
\lefthyphenmin=2
\righthyphenmin=3
\hyphenation{GP GPs VLA VLAs LoRA FlowDAgger LIBERO}
\flushbottom
\makeatletter
\twocolumn[{
\begin{minipage}{\textwidth}
\@maketitle
\vspace{-6pt}
\centering
    \includegraphics[width=0.99\linewidth,keepaspectratio]{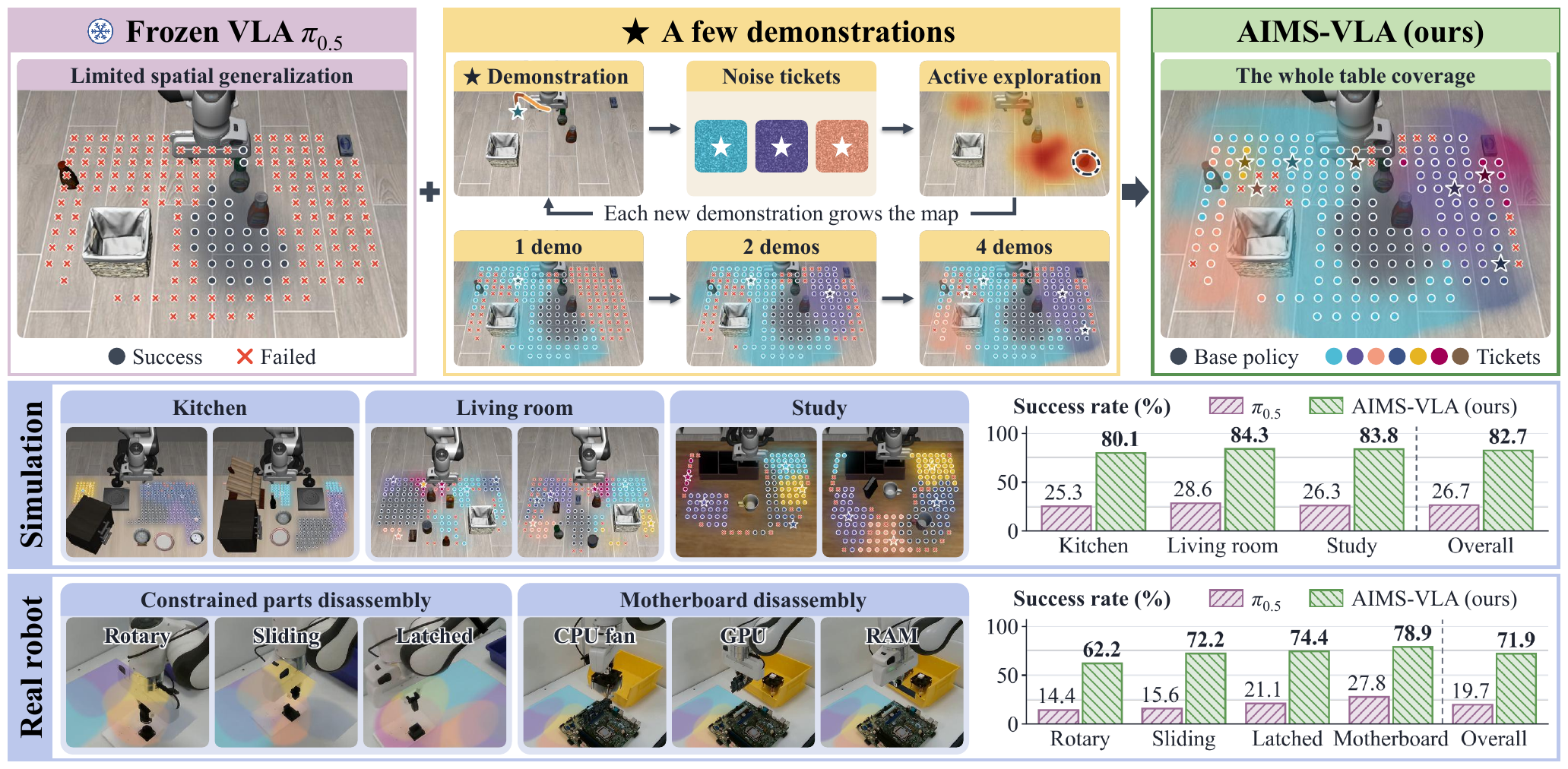}
    \captionsetup{hypcap=false,skip=4pt}
    \captionof{figure}{\textbf{AIMS-VLA overview.} A frozen VLA ($\pi_{0.5}$) succeeds within a limited region of the table. AIMS-VLA turns a few demonstrations into reusable noise tickets and uses active exploration to predict where each ticket can reach the interaction target, expanding coverage across the tabletop workspace.}
    \label{fig:teaser}
    \captionsetup{hypcap=true}
\vspace{1pt}
\end{minipage}
}]
\makeatother
\begingroup
\makeatletter
\renewcommand{\@makefntext}[1]{\noindent\@makefnmark#1}
\makeatother
\renewcommand{\thefootnote}{\fnsymbol{footnote}}
\footnotetext[1]{Corresponding authors.}
\footnotetext[0]{This work was partially supported by the U.S. National Science Foundation (NSF) under Grant Nos. 2422826, 2422640, and 2527316.}
\endgroup

\begin{abstract}
Vision-language-action (VLA) policies exhibit broad manipulation capabilities, yet even simple changes in object placement can sharply degrade their performance.
A key observation is that spatial shifts can disrupt the policy's early actions, preventing the robot from reaching states where its learned manipulation skills can succeed.
For flow-based VLAs such as \pizero, actions are generated from sampled noise, and different noise initializations can lead to markedly different behaviors.
This inspires the central idea behind our work: can we identify effective noise interventions from just a few demonstrations and reuse them across unseen object locations?
We introduce \method, a framework that transforms a few human demonstrations into reusable noise tickets and learns their spatial effectiveness through Bayesian active exploration.
Each demonstration is distilled into a compact, two-phase noise intervention that steers the frozen policy toward a favorable interaction state before standard Gaussian noise sampling resumes.
Short exploratory rollouts measure each option's approach error, allowing a shared Gaussian-process model to infer a Bayesian posterior over spatial approach reachability.
Guided by this posterior, a knowledge-gradient strategy selects object placements with the highest expected gain in workspace coverage, tests available policy options, and requests new demonstrations only when none reaches the target.
Exploration stops when further placements no longer justify their cost.
At deployment, the learned maps select the base policy or a ticket for the observed target location without exploratory trials.
We evaluate \method{} on dense grids of feasible object placements across the LIBERO suites in simulation and on real-world disassembly tasks with varying part positions.
Our method improves the full-task success rate of \pizero{} by 56.00 and 52.22 percentage points in simulation and on real hardware, respectively, while requiring fewer than six new demonstrations per task on average.
\end{abstract}

\section{Introduction}
\label{sec:intro}

Vision-language-action (VLA) models such as \pizero{} have acquired broad manipulation capabilities through pretraining on large-scale robot datasets~\cite{black2024pi0,pi05}. Supervised post-training on task-specific demonstrations enables these models to perform downstream manipulation tasks in familiar settings~\cite{pi05,kim2025oft}. In practical deployments, target objects can appear throughout the workspace, including at out-of-distribution (OOD) placements beyond the task-specific training distribution, where policy success can decline~\cite{fei2026liberoplus}. Extending reliable manipulation to these placements through additional demonstrations and policy updates increases adaptation costs~\cite{mandlekar2023mimicgen,kim2025oft}, motivating more data-efficient spatial generalization.

A common failure mode at OOD object placements arises during the approach phase, when the end effector misses the target or moves toward the wrong object before the policy can execute its learned manipulation skills. In flow-based VLAs, varying the sampled initial noise can alter the generated action trajectory under the same observation, allowing the robot's approach motion to be adjusted without retraining the policy~\cite{lipman2023flow,black2024pi0}. A well-chosen fixed noise initialization can improve the success rate of a frozen generative robot policy~\cite{patil2026golden}, while FlowDAgger learns observation-conditioned noise steering from human corrections~\cite{murray2026flowdagger}.

As the target moves across the workspace, the required approach motion changes, making the effectiveness of noise interventions dependent on object placement. An intervention learned at one placement may remain effective over a region, while interventions derived from different demonstrations can provide complementary spatial coverage. Identifying these regions allows existing interventions to be reused and helps determine where additional demonstrations are needed. Our key idea, illustrated in Figure~\ref{fig:teaser}, is therefore to progressively expand the policy's spatial coverage through active exploration, reusing effective noise interventions across object placements and acquiring new human demonstrations only where needed.

We introduce \method{} (\textbf{\underline{A}}ctive No\textbf{\underline{I}}se \textbf{\underline{M}}aps for \textbf{\underline{S}}patial Generalization of \textbf{\underline{V}}\textbf{\underline{L}}\textbf{\underline{A}} Policies), an active spatial adaptation framework that extends the workspace coverage of a frozen flow-based VLA using reusable noise interventions learned from a few human demonstrations.
By fitting noise parameters to demonstrated approach behavior, we construct \emph{noise tickets} that steer the policy toward the target and can remain effective across multiple object placements.
We use short exploratory rollouts and a shared Bayesian Gaussian-process model to learn reachability maps for existing tickets and predict the potential coverage of new ones.
Guided by the resulting posterior, a knowledge-gradient strategy selects object placements based on their expected improvement in workspace coverage, while new demonstrations are acquired when neither the base policy nor any existing ticket reaches the target.
At deployment, the learned maps select the base policy or a suitable noise ticket for target placements without exploratory trials.
Experiments on dense object-placement grids in LIBERO show that \method{} improves task success over the frozen \pizero{} baseline by 56.00 percentage points with fewer than six new demonstrations per task on average, and we further evaluate its effectiveness on real-world disassembly tasks with varying part positions. Our main contributions are:

\begin{itemize}

    \item \textbf{We introduce demonstration-derived noise tickets as spatially reusable interventions for frozen VLAs.}
    We fit noise parameters to each demonstration to construct a ticket that steers the frozen policy's approach across object placements within its effective region without updating model weights.

    \item \textbf{We develop Bayesian active noise maps for coverage-driven reuse and expansion of noise tickets.}
    A shared Gaussian-process model estimates the reachability of existing and potential new tickets, while knowledge-gradient exploration maximizes expected workspace coverage gain through selective exploration and demonstration acquisition.

    \item \textbf{We demonstrate that \method{} achieves data-efficient spatial generalization in simulation and real manipulation tasks.}
    Experiments on dense LIBERO placement grids and real-world disassembly tasks show that \method{} substantially improves task success over the frozen \pizero{} baseline across object placements with few additional human demonstrations.

\end{itemize}

\begin{figure*}[t]
    \centering
    \includegraphics[width=0.99\linewidth]{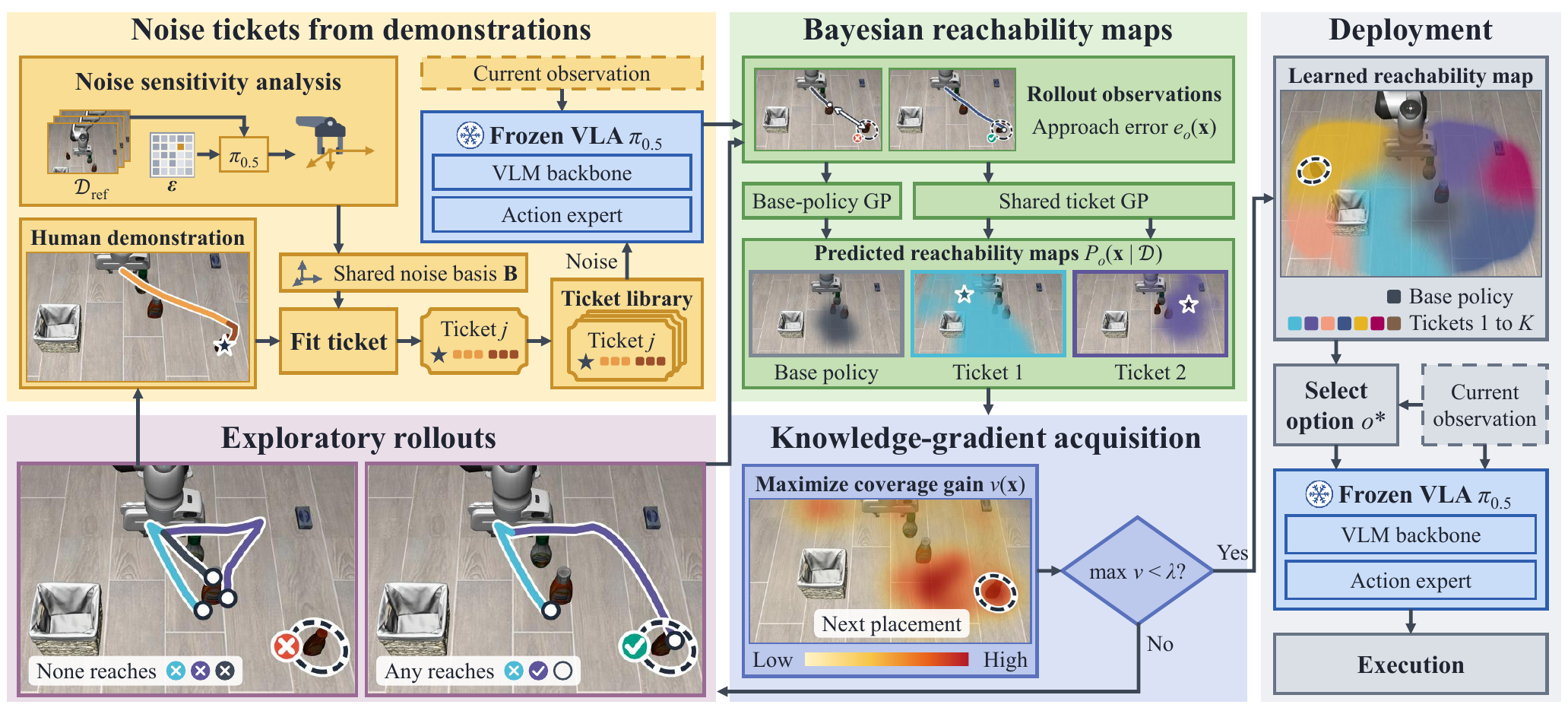}
    \caption{\textbf{The \method{} adaptation loop.}}

    \label{fig:overview}
\end{figure*}

\section{Related work}
\label{sec:related}

\subsection{Vision-language-action models}
Large-scale robot pretraining has enabled vision-language-action (VLA) models to acquire broad manipulation capabilities~\cite{oxe2024,octo2024}.
Autoregressive VLAs predict discrete action tokens~\cite{zitkovich2023rt2,kim2024openvla}, while diffusion-based policies model continuous action sequences~\cite{chi2023diffusion,liu2025rdt} and flow-based VLAs such as $\pi_0$ and $\pi_{0.5}$ generate continuous action chunks through conditional flow matching for precise manipulation~\cite{black2024pi0,pi05}.
Task-specific fine-tuning further improves downstream manipulation performance under in-distribution conditions~\cite{kim2025oft,pi05}.
However, achieving robust manipulation across the entire workspace remains challenging, particularly for OOD object placements~\cite{fei2026liberoplus}.

\subsection{Spatial generalization of VLA policies}
Spatial generalization of VLA policies has been explored through data augmentation, spatial representation learning, and action generation guidance.
Demonstration synthesis, 3D data generation, and compositional data collection broaden the object configurations and task conditions represented during training~\cite{mandlekar2023mimicgen,xu2026r2rgen,gao2024compositional}.
Spatial representation learning improves geometric grounding through voxel-based, multi-view, and 3D feature representations~\cite{shridhar2023peract,goyal2023rvt,gervet2023act3d,ke2025diffuser}, while recent VLAs incorporate spatial encodings, pose priors, and predictive geometric supervision~\cite{qu2025spatialvla,lin2026posevla,qian2026geopredict}.

Action generation can also be guided at execution time using value functions, visual foresight, and learned dynamics~\cite{nakamoto2024vgps,song2026fmsteer,zhang2026foreact,du2025dynaguide}.
For generative robot policies, noise-space steering provides a direct interface for adapting action generation while keeping the base policy frozen.
Existing methods search for effective noise initializations using rollout rewards~\cite{patil2026golden}, learn noise-space controllers through reinforcement learning~\cite{wagenmaker2025dsrl}, derive noise guidance from expert corrections or reference actions~\cite{murray2026flowdagger,tang2026frs}, and learn context-conditioned noise policies for adaptation~\cite{lu2026unisteer,lu2026nsl}.
As object placements vary across the workspace, the effectiveness of each noise intervention may also change, making its spatial applicability important for reliable reuse.

\subsection{Active data acquisition for robot learning}
Active data acquisition aims to improve robot learning efficiency by selecting where additional experience and expert supervision are most valuable.
Interactive imitation learning acquires expert corrections at learner-visited states, with human-gated and risk-aware methods regulating when supervision is requested~\cite{ross2011dagger,kelly2019hgdagger,hoque2021thrifty}.
For contextual robot skills, Maeda et al.~\cite{maeda2017active} use Gaussian-process-based suitability estimates to assess the generalization of learned movement primitives, while Conkey and Hermans~\cite{conkey2019active} actively select task conditions and use new demonstrations to update existing primitives or create new ones.
Kulak et al.~\cite{kulak2021active} further investigate uncertainty-based demonstration acquisition.
More broadly, fully Bayesian Gaussian processes account for hyperparameter uncertainty in active learning~\cite{riis2022fbgp}, while knowledge-gradient methods select measurements based on their expected value for subsequent decisions~\cite{frazier2009kg}.
Together, these studies motivate data-efficient demonstration acquisition guided by skill applicability and potential gains in spatial coverage.

\section{AIMS-VLA}
\label{sec:method}

Figure~\ref{fig:overview} provides an overview of \method{}.
We first formulate the spatial adaptation problem, then describe noise tickets from demonstrations, Bayesian reachability maps, and active exploration for workspace coverage.

\subsection{Problem formulation}
\label{sec:prelim}

\noindent\textbf{Action generation from noise.}
A frozen flow-based VLA $\pi_\theta$, with parameters $\theta$, receives an observation $\bo_t$ containing camera images, a language instruction, and robot proprioception, and generates an action chunk $\bA_t\in\mathbb R^{H\times d}$ of $H$ actions with model-space dimension $d$, including any padding.
With $D=Hd$, its initial noise $\beps_t\in\mathbb R^{H\times d}$ satisfies $\operatorname{vec}(\beps_t)\sim\mathcal N(\mathbf 0,\mathbf I_D)$, where $\operatorname{vec}$ denotes vectorization.
The policy integrates a learned velocity field $v_\theta$ over flow time $\tau\in[0,1]$~\cite{lipman2023flow,black2024pi0}:
\begin{equation}
    \frac{d\bA_t^\tau}{d\tau}
    =v_\theta(\bA_t^\tau,\tau,\bo_t),
    \qquad \bA_t^0=\beps_t.
    \label{eq:flow}
\end{equation}
Here $\bA_t^\tau$ is the intermediate action chunk, and the resulting action chunk is $\bA_t=F_\theta(\bo_t,\beps_t)$.
After decoding, the robot executes the first $h\le H$ actions before replanning. With $\theta$ fixed, the initial noise provides an input for steering action generation.

\noindent\textbf{Spatial adaptation objective.}
For a manipulation task, let $\cX=\{\bx_1,\ldots,\bx_m\}\subset\mathbb R^2$ denote $m$ feasible workspace placements of the interaction target, represented by planar coordinates $\bx_i$.
During adaptation, we evaluate the available policy options at selected placements and request a human demonstration when none reaches the interaction target.
Our goal is to improve full-task success across $\cX$ using few placements and demonstrations while keeping the VLA frozen.
We use approach reachability as a surrogate for selecting interventions and placements, and evaluate complete manipulation success through full task episodes.

\subsection{Noise tickets from demonstrations}
\label{sec:ticket}

\noindent\textbf{Noise intervention parameterization.}
Let $\phi(\bo,\bA)\in\mathbb R^3$ denote the end-effector displacement summary corresponding to the decoded actions over the executed portion of action chunk $\bA$, and define $\phi_{\bo}(\beps)=\phi(\bo,F_\theta(\bo,\beps))$.
Let $\mathcal D_{\mathrm{ref}}$ denote the existing reference demonstrations for the task. We select $N$ observations $\{\bo_n\}_{n=1}^N$ from $\mathcal D_{\mathrm{ref}}$ and, holding each observation and $\theta$ fixed, compute the noise-sensitivity Jacobians $\mathbf J_n=\left.\partial\phi_{\bo_n}(\beps)/\partial\operatorname{vec}(\beps)\right|_{\beps=\beps^{\mathrm{ref}}}\in\mathbb R^{3\times D}$ at a fixed reference noise $\beps^{\mathrm{ref}}\in\mathbb R^{H\times d}$.
The leading eigenvectors of their aggregated sensitivity matrix define a shared noise basis:
\begin{equation}
    \mathbf G=\frac{1}{N}\sum_{n=1}^{N}\mathbf J_n^\top\mathbf J_n,
    \qquad \bB=[\mathbf v_1,\ldots,\mathbf v_r]\in\mathbb R^{D\times r},
    \label{eq:basis}
\end{equation}
where $1\le r<D$ and $\mathbf v_1,\ldots,\mathbf v_r$ are orthonormal eigenvectors corresponding to the $r$ largest eigenvalues of $\mathbf G$. The task-specific basis $\bB$ remains fixed and is shared by all tickets for that task. Let $\bar{\bq}\in\mathbb R^D$ be a fixed unit vector orthogonal to $\bB$.
For coefficients $\bc\in\mathcal C=\{\bc\in\mathbb R^r:\|\bc\|_2^2\le D\}$, we define the noise intervention $\beps(\bc)\in\mathbb R^{H\times d}$ by
\begin{equation}
    \operatorname{vec}(\beps(\bc))
    =\bB\bc+\sqrt{D-\|\bc\|_2^2}\,\bar{\bq}.
    \label{eq:ticket}
\end{equation}
As $\bB^\top\bar{\bq}=\mathbf 0$ and $\bB^\top\bB=\mathbf I_r$, this construction preserves $\|\operatorname{vec}(\beps(\bc))\|_2^2=D$ while varying the noise along the motion-sensitive subspace.

\noindent\textbf{Noise ticket fitting.}
When no available option reaches an explored placement, a newly acquired human demonstration $j$ provides observation and action-chunk pairs $\{(\bo_n,\bA_n^{\mathrm{demo}})\}$ during the approach.
We divide the recorded approach into its main motion and final alignment, indexed by the time-step sets $\mathcal S_{j,\mathrm{main}}$ and $\mathcal S_{j,\mathrm{align}}$.
For $q\in\{\mathrm{main},\mathrm{align}\}$, the ticket coefficients are fitted by
\begin{equation}
    \bc_j^q=\argmin_{\bc\in\mathcal C}
    \sum_{n\in\mathcal S_{j,q}}
    \left\|\phi_{\bo_n}(\beps(\bc))
    -\phi(\bo_n,\bA_n^{\mathrm{demo}})\right\|_2^2.
    \label{eq:fit}
\end{equation}
The ticket $\mathcal T_j$ stores the two fitted vectors, the demonstration site $\bs_j\in\cX$, and a minimum switching time $\kappa_j$ derived from the demonstration's transition from fast motion to slow alignment.
Fitting uses recorded observations and evaluations of the frozen policy, without additional robot rollouts. Appendix~\ref{sec:supp-settings} provides construction and fitting details.

\noindent\textbf{Ticket execution.}
Starting at the first action, ticket $j$ supplies $\beps(\bc_j^{\mathrm{main}})$ at successive replanning steps. Once $\kappa_j$ has elapsed, the first step that fails to reduce horizontal target distance triggers a one-way switch to $\beps(\bc_j^{\mathrm{align}})$.
The policy continues to condition its generated actions on the current observation $\bo_t$, so the same fitted ticket can produce different trajectories at different placements.
The approach ends at the first task-specific interaction event, such as a gripper-closure command or detected contact, or at a predefined step limit. Standard Gaussian noise sampling resumes at the next replanning step for the remaining manipulation.
For ordered multi-component tasks, a sequence ticket bundles one two-phase intervention per component, activated at the start of that component.
We denote the unmodified policy by option $0$. After $K$ tickets have been acquired, the available option set is $\cO=\{0,1,\ldots,K\}$. Initially, $K=0$ and $\cO=\{0\}$.

\subsection{Bayesian reachability maps}
\label{sec:map}

A fitted ticket can be reused across placements, but the region where it reaches the interaction target is initially unknown.
We measure approach quality through exploratory rollouts and use a shared Bayesian model to estimate the spatial reachability of existing and prospective tickets.

\begin{algorithm}[t]
\caption{\method{}}
\label{alg:anm}
\begin{algorithmic}[1]
\Require Frozen policy $\pi_\theta$, existing reference demonstrations $\mathcal D_{\mathrm{ref}}$, workspace $\cX$, cost threshold $\lambda$
\State Build shared basis $\bB$ from $\mathcal D_{\mathrm{ref}}$
\State Set $K\gets0$, $\cO\gets\{0\}$, and $\cD\gets\emptyset$
\State Initialize Bayesian reachability priors
\While{$\max_{\bx\in\cX}\nu(\bx)\ge\lambda$}
    \State $\bx\gets\argmax_{\bx'\in\cX}\nu(\bx')$
    \State Place the target at $\bx$ and set $\mathrm{reached}\gets\textbf{false}$
    \For{$o\in\cO$ in decreasing order of $P_o(\bx\mid\cD)$}
        \State Measure $z_o(\bx)$ and append $(o,\bx,z_o(\bx))$ to $\cD$
        \If{$z_o(\bx)\le0$}
            \State $\mathrm{reached}\gets\textbf{true}$
            \State \textbf{break}
        \EndIf
    \EndFor
    \If{not $\mathrm{reached}$}
        \State Acquire a demonstration and fit ticket $\mathcal T_{K+1}$
        \State $K\gets K+1$, $\cO\gets\cO\cup\{K\}$
        \State Evaluate the new ticket and append its observation to $\cD$
    \EndIf
    \State Update the Bayesian reachability maps
\EndWhile
\State \textbf{Deployment:} observe $\hat\bx$ and execute $o^\star(\hat\bx)$
\end{algorithmic}
\end{algorithm}

\noindent\textbf{Reachability measurements.}
We train a visual perception module to localize task-relevant interaction regions using existing task demonstrations annotated offline by a vision-language model.
At execution time, camera calibration maps detected interaction regions to horizontal workspace coordinates, and robot proprioception provides the end-effector position in the same frame.
For a single-component task, an exploratory rollout of option $o\in\cO$ at placement $\bx\in\cX$ ends at the approach event or step limit defined in Section~\ref{sec:ticket}.
Let $\bp_{\mathrm{end}}\in\mathbb R^2$ be the final horizontal end-effector position and $\hat\bx_{\mathrm{end}}\in\mathbb R^2$ the calibrated reference position of the detected interaction region at that time.
We define the approach error $e_o(\bx)>0$ as the distance $\|\bp_{\mathrm{end}}-\hat\bx_{\mathrm{end}}\|_2$ with a small positive numerical floor, and let $\rho(\bx)>0$ be the task-specific interaction tolerance.
The normalized reachability measurement is
\begin{equation}
    z_o(\bx)=\log\!\left(\frac{e_o(\bx)}{\rho(\bx)}\right).
    \label{eq:obs}
\end{equation}
An approach is reachable when $z_o(\bx)\le0$. This criterion measures proximity to the interaction target, while task success requires completing the manipulation.
After $L$ exploratory measurements, the reachability dataset is $\cD=\{(o_\ell,\bx_\ell,z_\ell)\}_{\ell=1}^{L}$.

\noindent\textbf{Shared Bayesian model.}
For ticket $j\ge1$ with site $\bs_j$, we model its reachability measurement at placement $\bx$ as
\begin{equation}
    z_j(\bx)=\bbeta^\top\bh(\bx,\bs_j)
    +g(\bx)+f_j(\bx)+\eta,
    \label{eq:gp}
\end{equation}
where $\bh(\bx,\bs_j)=[1,\|\bx-\bs_j\|_2]^\top$, the coefficients $\bbeta\in\mathbb R^2$ have a Gaussian prior, and $\eta\sim\mathcal N(0,\sigma_n^2)$ is independent observation noise.
The shared spatial term $g\sim\mathcal{GP}(0,\sigma_g^2k)$ captures effects common to tickets, while the independent processes $f_j\sim\mathcal{GP}(0,\sigma_f^2k)$ capture ticket-specific variation.
Here $k$ is a squared-exponential kernel with a separate length scale for each workspace axis~\cite{rasmussen2006gp}.
The trend $\bbeta^\top\bh(\bx,\bs_j)$ links each ticket to the distance from its demonstration site. The base policy, option $0$, has a separate Gaussian-process model. The shared trend and process also provide a predictive distribution for a potential new ticket at candidate site $\bs\in\cX$.
Observations from acquired tickets inform $\bbeta$ and $g$, while a prospective ticket's residual process follows the prior of $f_j$. Before the first ticket is acquired, this prospective model is defined by its prior.
Appendix~\ref{sec:supp-prospective} derives the covariance underlying this prediction. Let $\psi$ denote the Gaussian-process hyperparameters. Conditional on $\cD$ and $\psi$, the posterior predictive distribution of the reachability measurement $z_o(\bx)$ is Gaussian with mean $\mu_{o,\psi}(\bx)$ and standard deviation $\sigma_{o,\psi}(\bx)>0$.
With $\Phi$ denoting the standard normal cumulative distribution function, the probability that option $o$ reaches $\bx$ is
\begin{equation}
    P_o(\bx\mid\cD)=
    \mathbb E_{\psi\mid\cD}\!\left[
    \Phi\!\left(-\frac{\mu_{o,\psi}(\bx)}{\sigma_{o,\psi}(\bx)}\right)
    \right].
    \label{eq:preach}
\end{equation}
We approximate the expectation with hyperparameter posterior samples~\cite{riis2022fbgp}.
The probabilities $\{P_o(\cdot\mid\cD)\}_{o\in\cO}$ form the maps of predicted approach reachability.

\begin{figure*}[t]
  \centering
  \includegraphics[width=0.99\linewidth]{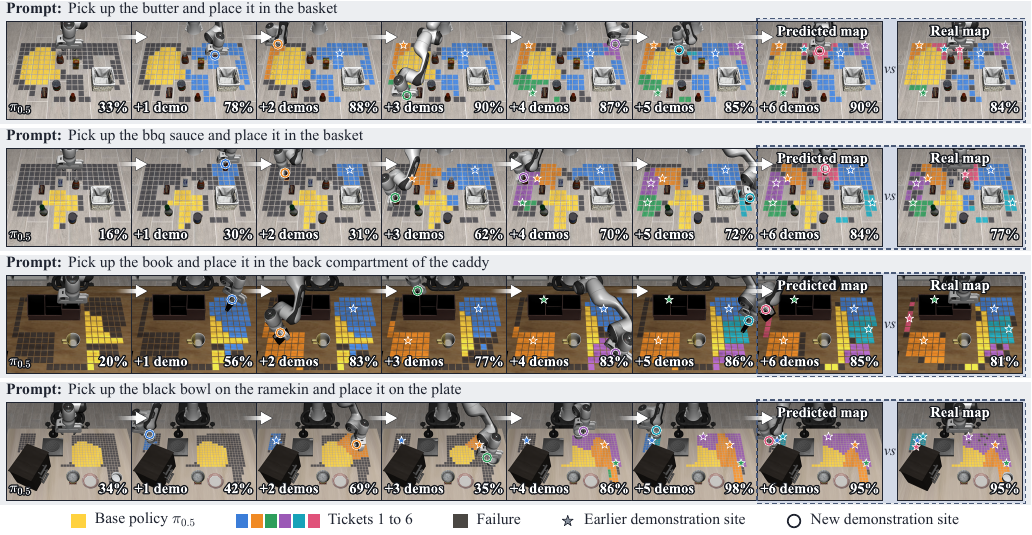}
  \caption{\textbf{Workspace coverage in simulation across demonstration rounds.} Predicted approach reachability is shown alongside measured full-task success (real map).}
  \label{fig:progress}
\end{figure*}

\subsection{Active exploration for workspace coverage}
\label{sec:kg}

The reachability model supports option selection at deployment and estimates how exploration can expand the workspace covered by the current tickets.
We select exploration placements according to their expected improvement in deployment reachability.

\noindent\textbf{Coverage objective and deployment.}
For a target at $\bx$, the deployment rule selects the option $o^\star(\bx)=\argmax_{o\in\cO}P_o(\bx\mid\cD)$ with the highest predicted reachability.
Given the current options and observations, the expected number of reachable workspace positions is
\begin{equation}
    J(\cO,\cD)=\sum_{i=1}^{m}
    \max_{o\in\cO}P_o(\bx_i\mid\cD).
    \label{eq:objective}
\end{equation}
This objective measures expected approach coverage under the deployment rule and accounts for newly acquired tickets through changes to $\cO$.

\noindent\textbf{Knowledge gradient acquisition.}
An exploration round at placement $\bx$ produces rollout observations and adds a new ticket if none of the available options reaches the target.
Let $(\cO_{\bx}^{+},\cD_{\bx}^{+})$ denote the resulting option set and accumulated observations, which depend on the exploration outcomes.
We define the expected coverage gain~\cite{frazier2008kg,frazier2009kg} by
\begin{equation}
    \nu(\bx)=\mathbb E\!\left[
        J(\cO_{\bx}^{+},\cD_{\bx}^{+})
        \mid\cO,\cD,\bx
    \right]-J(\cO,\cD).
    \label{eq:kg}
\end{equation}
We estimate this expectation by Monte Carlo, jointly sampling rollout measurements and simulating sequential option tests with ticket acquisition when all existing options fail, as detailed in Appendix~\ref{sec:supp-acquisition}.
The strategy selects placements that can improve option selection across the workspace or extend coverage through additional tickets.

\noindent\textbf{Exploration procedure.}
We construct the shared noise basis offline from $\mathcal D_{\mathrm{ref}}$ and begin exploration with $\cO=\{0\}$ and no reachability observations. Gaussian-process priors define the initial predictions for the base policy and prospective tickets.
At each round, we choose $\bx^{\mathrm{next}}=\argmax_{\bx\in\cX}\nu(\bx)$ and test available options in decreasing order of their predicted reachability, stopping when one reaches the interaction target.
If none reaches the target, we acquire a human demonstration and fit a new ticket. Measurements from tested options, including each newly fitted ticket, update the reachability posterior.
Exploration ends when $\max_{\bx\in\cX}\nu(\bx)<\lambda$, where $\lambda>0$ is a placement-cost threshold expressed in expected reachable positions.
At deployment, the system obtains the calibrated interaction location $\hat\bx$ and executes $o^\star(\hat\bx)$ without exploratory trials. \Cref{alg:anm} summarizes the procedure.

\section{Experiments}
\label{sec:exp}

\begin{table*}[t]
    \centering
    \caption{Simulation task success with up to 30 adaptation interactions per task. Pink, peach, and yellow mark the top three means within each column, with the best in bold.}
    \label{tab:libero_scene_benchmark}
    \begingroup
    \normalsize
    \setlength{\tabcolsep}{0pt}
    \setlength{\fboxsep}{0pt}
    \renewcommand{\arraystretch}{1}
    \def\AIMSBodyMethod#1{\makebox[0.25\textwidth][l]{\rule[-4pt]{0pt}{13.6pt}#1}}
    \def\AIMSBodyCell#1#2{\colorbox{#1}{\makebox[0.1875\textwidth][c]{\rule[-4pt]{0pt}{13.6pt}#2}}}
    \def\AIMSBodySR#1#2{#1\,\ensuremath{\pm}\,#2}
    \def\AIMSBodyBest#1#2{\textbf{#1}\,\ensuremath{\pm}\,#2}
    \begin{tabular}{@{}l@{}c@{}c@{}c@{}c@{}}
        \toprule
        & \multicolumn{4}{c}{\textbf{Success Rate (\%) $\uparrow$}} \\
        \cmidrule(lr){2-5}
        \AIMSBodyMethod{\textbf{Method}} & \AIMSBodyCell{white}{\textbf{Kitchen}} & \AIMSBodyCell{white}{\textbf{Living Room}} & \AIMSBodyCell{white}{\textbf{Study}} & \AIMSBodyCell{white}{\textbf{Overall}} \\
        \midrule
        \AIMSBodyMethod{$\pi_{0.5}$ (base)~\cite{pi05}} & \AIMSBodyCell{white}{\AIMSBodySR{25.33}{0.92}} & \AIMSBodyCell{white}{\AIMSBodySR{28.59}{1.28}} & \AIMSBodyCell{white}{\AIMSBodySR{26.26}{0.77}} & \AIMSBodyCell{white}{26.70} \\
        \AIMSBodyMethod{LoRA-SFT~\cite{hu2022lora}} & \AIMSBodyCell{RankThird}{\AIMSBodySR{52.73}{1.65}} & \AIMSBodyCell{RankThird}{\AIMSBodySR{58.40}{1.80}} & \AIMSBodyCell{RankThird}{\AIMSBodySR{56.85}{1.55}} & \AIMSBodyCell{RankThird}{55.95} \\
        \AIMSBodyMethod{LoRA-DAgger~\cite{hu2022lora,ross2011dagger}} & \AIMSBodyCell{white}{\AIMSBodySR{49.16}{0.93}} & \AIMSBodyCell{white}{\AIMSBodySR{52.43}{1.30}} & \AIMSBodyCell{white}{\AIMSBodySR{50.14}{1.70}} & \AIMSBodyCell{white}{50.55} \\
        \AIMSBodyMethod{FlowDAgger~\cite{murray2026flowdagger}} & \AIMSBodyCell{RankSecond}{\AIMSBodySR{60.55}{2.03}} & \AIMSBodyCell{RankSecond}{\AIMSBodySR{62.06}{1.84}} & \AIMSBodyCell{RankSecond}{\AIMSBodySR{61.50}{1.71}} & \AIMSBodyCell{RankSecond}{61.36} \\
        \AIMSBodyMethod{\textbf{AIMS-VLA (ours)}} & \AIMSBodyCell{RankFirst}{\AIMSBodyBest{80.11}{1.64}} & \AIMSBodyCell{RankFirst}{\AIMSBodyBest{84.26}{1.82}} & \AIMSBodyCell{RankFirst}{\AIMSBodyBest{83.82}{1.92}} & \AIMSBodyCell{RankFirst}{\textbf{82.70}} \\
        \bottomrule
    \end{tabular}
    \endgroup
\end{table*}

\begin{table*}[t]
    \centering
    \caption{\textbf{Ablation results in simulation.} Results are averaged over three seeds, with interactions reported per task. Colors rank values within each column as in Table~\ref{tab:libero_scene_benchmark}.}
    \label{tab:aims_vla_ablation}
    \begingroup
    \small
    \setlength{\tabcolsep}{0pt}
    \setlength{\fboxsep}{0pt}
    \renewcommand{\arraystretch}{1}
    \def\AIMSAbStrut{\rule[-3.7pt]{0pt}{13.5pt}}
    \def\AIMSAbMethod#1#2{\colorbox{#1}{\makebox[0.31\textwidth][l]{\AIMSAbStrut\hspace{3pt}#2}}}
    \def\AIMSAbSR#1#2{\colorbox{#1}{\makebox[0.10\textwidth][c]{\AIMSAbStrut#2}}}
    \def\AIMSAbCost#1#2{\colorbox{#1}{\makebox[0.096666\textwidth][c]{\AIMSAbStrut#2}}}
    \begin{tabular}{@{}l@{}c@{}c@{}c@{}c@{}c@{}c@{}c@{}}
        \toprule
        & \multicolumn{4}{c}{\textbf{Success Rate (\%) $\uparrow$}}
          & \multicolumn{3}{c}{\textbf{Interactions per Task $\downarrow$}} \\
        \cmidrule(lr){2-5}\cmidrule(lr){6-8}
        \AIMSAbMethod{white}{\textbf{Variant}}
          & \AIMSAbSR{white}{\textbf{Kitchen}}
          & \AIMSAbSR{white}{\textbf{Living Room}}
          & \AIMSAbSR{white}{\textbf{Study}}
          & \AIMSAbSR{white}{\textbf{Overall}}
          & \AIMSAbCost{white}{\textbf{Demos}}
          & \AIMSAbCost{white}{\textbf{Placements}}
          & \AIMSAbCost{white}{\textbf{Total}} \\
        \midrule
        \AIMSAbMethod{white}{Single-phase Ticket} & \AIMSAbSR{RankThird}{59.14} & \AIMSAbSR{RankThird}{62.29} & \AIMSAbSR{RankThird}{63.13} & \AIMSAbSR{RankThird}{61.50} & \AIMSAbCost{white}{13.85} & \AIMSAbCost{RankThird}{21.86} & \AIMSAbCost{white}{35.71} \\
        \AIMSAbMethod{white}{Independent Ticket Models} & \AIMSAbSR{RankSecond}{65.22} & \AIMSAbSR{RankSecond}{69.65} & \AIMSAbSR{RankSecond}{68.32} & \AIMSAbSR{RankSecond}{67.70} & \AIMSAbCost{white}{8.97} & \AIMSAbCost{white}{22.76} & \AIMSAbCost{white}{31.73} \\
        \AIMSAbMethod{white}{Random Acquisition} & \AIMSAbSR{white}{42.73} & \AIMSAbSR{white}{46.20} & \AIMSAbSR{white}{48.58} & \AIMSAbSR{white}{45.82} & \AIMSAbCost{RankThird}{5.92} & \AIMSAbCost{white}{24.80} & \AIMSAbCost{RankThird}{30.72} \\
        \AIMSAbMethod{white}{No New-ticket Acquisition Value} & \AIMSAbSR{white}{48.99} & \AIMSAbSR{white}{55.20} & \AIMSAbSR{white}{54.18} & \AIMSAbSR{white}{52.74} & \AIMSAbCost{RankFirst}{\textbf{4.19}} & \AIMSAbCost{RankSecond}{19.22} & \AIMSAbCost{RankSecond}{23.41} \\
        \midrule
        \AIMSAbMethod{white}{\textbf{AIMS-VLA (Full)}} & \AIMSAbSR{RankFirst}{\textbf{80.11}} & \AIMSAbSR{RankFirst}{\textbf{84.26}} & \AIMSAbSR{RankFirst}{\textbf{83.82}} & \AIMSAbSR{RankFirst}{\textbf{82.70}} & \AIMSAbCost{RankSecond}{5.90} & \AIMSAbCost{RankFirst}{\textbf{14.05}} & \AIMSAbCost{RankFirst}{\textbf{19.95}} \\
        \bottomrule
    \end{tabular}
    \endgroup
\end{table*}

\subsection{Experimental setup}
\label{sec:setup}

\noindent\textbf{Simulation benchmark.}
To evaluate workspace coverage, we construct a benchmark of 78 LIBERO tasks~\cite{liu2023libero}, grouped by task context into Kitchen (36), Living Room (28), and Study (14).
We include all single-step tasks satisfying the planar relocation protocol in Section~\ref{sec:supp-benchmark}.
Target instances must be distinguishable by appearance and instruction-specified direct-support context.
Single-step tasks have one manipulation objective, including pick-and-place and individual articulated-object operations.
For each task, we vary the interaction target on a grid with 5 cm spacing along both axes and exclude positions that violate geometric or collision constraints.
We evaluate complete task success over the entire feasible grid.
Outcomes are pooled within each category and across all categories for Overall, then averaged over three independent seeds.
Category entries also report sample SD, and ablations use the same point-weighted aggregation.

\noindent\textbf{Implementation details.}
All simulation methods start from the publicly released $\pi_{0.5}$-LIBERO checkpoint~\cite{pi05} and share access to the existing demonstration pool $\mathcal D_{\mathrm{ref}}$.
For real-robot experiments, \method{} and the base policy share a checkpoint fine-tuned on 50 laboratory demonstrations per task.
In both settings, we compute the fixed noise basis once offline from Jacobians at observations in $\mathcal D_{\mathrm{ref}}$.
We set $\lambda=1$ expected reachable grid position, with no separate demonstration penalty in the acquisition objective.
Reported demonstration counts include only new adaptation demonstrations.

\noindent\textbf{Baselines and adaptation budget.}
We compare with the base $\pi_{0.5}$ policy~\cite{pi05}, LoRA-SFT, LoRA-DAgger, and FlowDAgger~\cite{murray2026flowdagger} in simulation.
LoRA-SFT updates low-rank policy adapters~\cite{hu2022lora} using additional demonstrations.
LoRA-DAgger trains these adapters through dataset aggregation~\cite{ross2011dagger} with expert corrections collected during policy execution.
FlowDAgger inverts expert actions into noise targets and trains an observation-conditioned noise policy while keeping the VLA frozen. Appendix~\ref{sec:supp-baseline-protocol} details baseline training and supervision.
The main comparison allows up to 30 adaptation interactions per task, and the base policy receives no additional adaptation.
Each adaptation round counts once, as a demonstration, a continuous expert-correction segment, or a placement-only round without either form of supervision.
Approach-only tests of multiple options share a round while the target location and task-relevant state remain unchanged.

\subsection{Experimental results}
\label{sec:main}

\noindent\textbf{Baseline comparison.}
Table~\ref{tab:libero_scene_benchmark} shows that \method{} achieves 82.70\% Overall success, improving on the base policy by 56.00 percentage points.
It exceeds the strongest evaluated baseline, FlowDAgger, by 21.34 points, showing an advantage over observation-conditioned noise steering with the same frozen VLA.
Success exceeds 80\% in every category, with consistent gains over all baselines across task contexts.
These gains are achieved with an average of 19.95 adaptation interactions per task, while the adaptation baselines use all 30, as detailed in Figure~\ref{fig:supp-alloc}.

Table~\ref{tab:supp-unvisited} further evaluates placements unvisited by any compared method during adaptation.
On this common subset, \method{} achieves 81.34\% success compared with 60.36\% for FlowDAgger, supporting ticket reuse beyond the placements used to build the maps.

\begin{figure*}[t]
    \centering
    \includegraphics[width=0.99\linewidth]{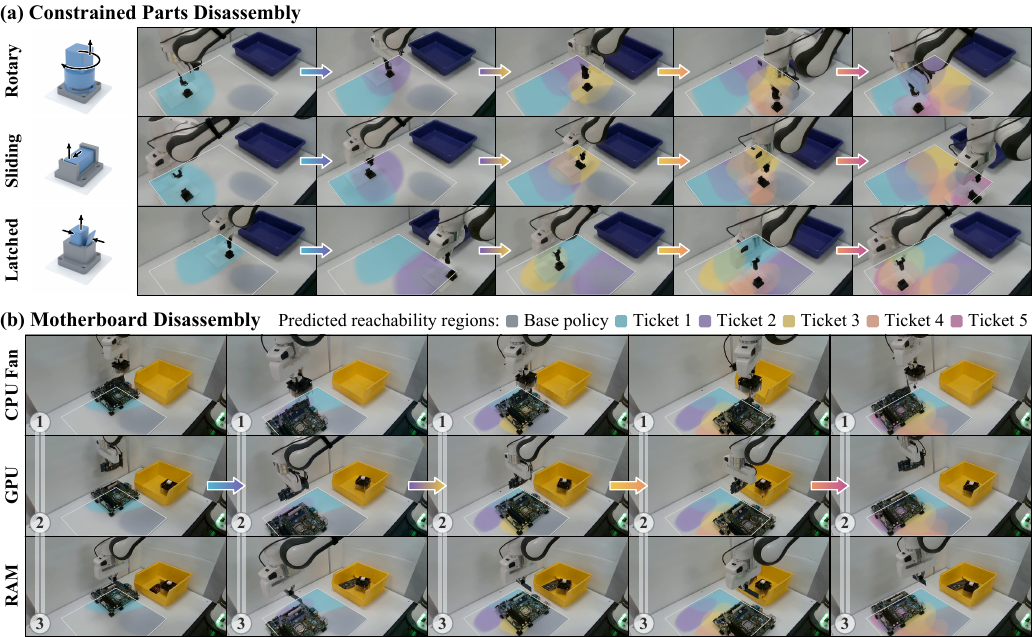}
    \caption{\textbf{Real-robot disassembly.}
    (a) Constrained parts. (b) CPU Fan, GPU, and RAM removal in sequence.
    Colors identify the base policy and tickets in maps of predicted approach reachability.}
    \label{fig:real_robot_disassembly}
\end{figure*}

\begin{figure}[t]
    \centering
    \includegraphics[width=0.99\linewidth]{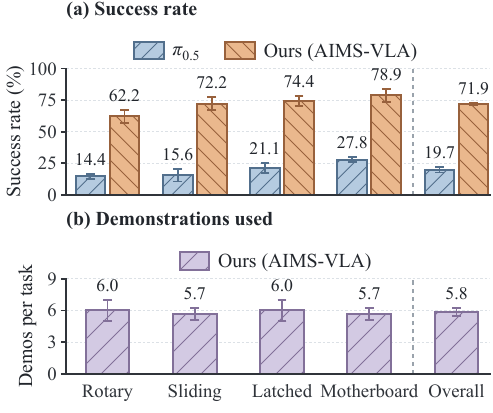}
    \caption{\textbf{Real-robot results.}
    (a) Measured task success. (b) New demonstrations per task.}
    \label{fig:real_robot_success_and_demos}
\end{figure}

\noindent\textbf{Ablation study.}
Table~\ref{tab:aims_vla_ablation} examines ticket parameterization, cross-ticket sharing, and placement selection at stopping without an interaction cap.
The full method shares its results with the main comparison, as every run stopped before 30 interactions.
Single-phase Ticket uses one intervention throughout the approach, reducing success to 61.50\% while more than doubling the demonstration count.
This supports separate interventions for main motion and final alignment.
Independent Ticket Models requires more placements yet achieves lower success, indicating that shared spatial information improves exploration efficiency.

Random Acquisition and No New-ticket Acquisition Value change placement selection while retaining the full knowledge-gradient stopping criterion and demonstration requests when all options fail.
Random sampling achieves substantially lower success with nearly the same demonstration count, highlighting the importance of placement selection.
The variant without prospective-ticket value also starts at a random placement.
Relative to this variant, the full method uses 1.71 more demonstrations and 5.17 fewer placement-only rounds per task, achieving higher success at a lower total interaction cost.
This suggests that anticipating new tickets' coverage helps direct demonstrations to sites that reduce subsequent exploration.

\noindent\textbf{Spatial coverage analysis.}
Figure~\ref{fig:progress} illustrates spatial reuse: tickets fitted at individual demonstration sites cover broader, complementary regions as demonstrations accumulate.
Figure~\ref{fig:supp-reach} links approach reachability to complete task outcomes: conditional task success averages 93.6\% when the approach meets its tolerance and 12.0\% otherwise.
This separation supports approach reachability as an informative signal for selecting options through short exploratory trials.
The final measured task-success maps also depend on the subsequent manipulation, while Figure~\ref{fig:supp-calibration} assesses calibration of the approach predictions separately.

\subsection{Real-robot experiments}
\label{sec:real}

We use a Franka Research 3 robot with an external RealSense D415 camera and a wrist-mounted Luxonis OAK-D camera.
The base policy and \method{} are evaluated on three constrained-part tasks and motherboard disassembly.
Each task is tested at 30 positions held out from demonstration collection and exploratory map updates, with one execution per position.
Three independent adaptation runs each use newly collected demonstrations and a separate ticket library.
Figure~\ref{fig:real_robot_success_and_demos} reports task success and demonstration counts as mean $\pm$ sample SD across runs.
Overall pools the four tasks' test outcomes within each run, and the demonstration count is averaged per task.
At these held-out positions, \method{} achieves 71.94\% Overall success, a 52.22-point gain over the base policy, with 5.83 new demonstrations per task.
Table~\ref{tab:supp-robot-baselines} shows that the advantage extends to LoRA-SFT and FlowDAgger across all four tasks, with FlowDAgger reaching 50.56\% Overall after 30 adaptation interactions.

\noindent\textbf{Component disassembly.}
Rotary, Sliding, and Latched require clockwise rotation followed by extraction, a short horizontal pull followed by lifting, and inward latch compression followed by lifting, respectively.
Figure~\ref{fig:real_robot_disassembly}a shows predicted approach reachability across demonstration rounds for the constrained parts.
Success improves across all three mechanisms, showing that approach steering benefits tasks with distinct subsequent release motions.

\noindent\textbf{Motherboard disassembly.}
Figure~\ref{fig:real_robot_disassembly}b shows CPU Fan, GPU, and RAM removal in sequence.
Each complete demonstration yields a sequence ticket with component-specific two-phase interventions.
Exploration uses the mean approach error across components, while task success requires removing all three in order.
Sequence success improves from 27.78\% to 78.89\%, supporting approach steering for complete disassembly.

\section{Conclusion}
\label{sec:conclusion}

We presented \method{} for improving the spatial generalization of frozen flow-based VLAs through reusable noise tickets and Bayesian reachability maps.
Active exploration identifies where existing interventions can be reused and where new demonstrations are needed, while the learned maps guide deployment without exploratory trials.
Experiments on LIBERO and real-robot disassembly show gains of more than 50 percentage points in full-task success over the base policy, using fewer than six new demonstrations per task on average.
During adaptation, approach-only trials allow multiple options to be tested at the same placement without repeated scene resets, reducing human intervention.
The resulting maps capture approach reachability, while complete task success also depends on the subsequent manipulation.
Future work will selectively combine task-completion feedback with approach measurements to capture these outcomes while preserving efficient exploration.

\section*{LLM Usage Statement}
Claude and Codex were used to assist with code development, figure preparation, and manuscript polishing. The authors are responsible for all code, analyses, and reported results.

{
    \small
    \bibliographystyle{ieeenat_fullname}
    \bibliography{main}
}

\clearpage
\raggedbottom
\setlength{\dbltextfloatsep}{11pt plus 2pt minus 2pt}
\nobalance
\appendix
\setcounter{equation}{0}
\setcounter{figure}{0}
\setcounter{table}{0}
\renewcommand{\theequation}{S\arabic{equation}}
\renewcommand{\thefigure}{S\arabic{figure}}
\renewcommand{\thetable}{S\arabic{table}}
\renewcommand{\theHequation}{supp.\arabic{equation}}
\renewcommand{\theHfigure}{supp.\arabic{figure}}
\renewcommand{\theHtable}{supp.\arabic{table}}
\lefthyphenmin=2
\righthyphenmin=3
\hyphenation{GP GPs VLA VLAs LoRA FlowDAgger LIBERO}
\renewcommand{\topfraction}{0.80}
\maketitlesupplementary

\noindent Sections~\ref{sec:supp-additional-method} and~\ref{sec:supp-benchmark} provide method details and evaluation protocols.
Section~\ref{sec:supp-simulation} examines generalization to unvisited placements, reachability calibration, and interaction costs, while Section~\ref{sec:supp-robot} presents additional real-robot baseline comparisons and task executions.

\section{Additional Method Details}
\label{sec:supp-additional-method}

\subsection{Noise ticket construction and execution}
\label{sec:supp-ticket}

We compute the task-specific sensitivity basis once offline from existing demonstrations shared by all methods, as specified in Sec.~\ref{sec:supp-baseline-protocol}.
For a unit noise direction $\mathbf u$, the frozen policy's Jacobian $\mathbf J_n$ gives the local displacement change at reference observation $\mathbf o_n$, with average squared sensitivity
\begin{equation}
    \frac{1}{N}\sum_{n=1}^{N}\|\mathbf J_n\mathbf u\|_2^2
    =\mathbf u^\top\mathbf G\mathbf u .
    \label{eq:supp-direction}
\end{equation}
The leading $r$ eigenvectors therefore retain the most motion-sensitive orthonormal directions, giving the fixed basis in Eq.~\eqref{eq:basis} of the main paper without new demonstrations or robot rollouts. In our real-robot setup, the Franka receives eight-dimensional actions comprising seven joint commands and one gripper command.
Forward kinematics converts the decoded joint actions into the end-effector displacement summary.
In both settings, the policy uses $H=10$ steps with $d=32$ padded dimensions, giving $D=Hd=320$ noise dimensions, and executes the first $h=5$ actions before replanning.
We retain $r=3$ sensitivity directions for both phases.

\paragraph{Two-phase design.}
Separate coefficients accommodate sustained approach motion and precise local alignment within the same basis.
After the demonstration-derived minimum time $\kappa_j$, the first replanning step without reduced horizontal target distance triggers a one-way switch to alignment.
Standard Gaussian noise resumes after the approach.
Table~\ref{tab:aims_vla_ablation} of the main paper shows that two-phase tickets achieve higher success with fewer demonstrations than single-phase tickets.

\subsection{Reachability of a prospective ticket}
\label{sec:supp-prospective}

The prospective-ticket prediction follows from the model in Eq.~\eqref{eq:gp} of the main paper.
For measurements $a,b$ with ticket indices $j_a,j_b\geq1$, write $\mathbf h_a=\mathbf h(\mathbf x_a,\mathbf s_{j_a})$ and $k_{ab}=k(\mathbf x_a,\mathbf x_b)$, with $\mathbf h_b$ defined analogously.
At fixed hyperparameters, independent trend and GP priors give
\begin{equation}
\begin{aligned}
    K_{ab}={}&\mathbf h_a^\top\boldsymbol\Sigma_\beta\mathbf h_b
              +\sigma_g^2 k_{ab} \\
            &+\mathbf 1_{j_a=j_b}\,\sigma_f^2 k_{ab}
              +\mathbf 1_{a=b}\,\sigma_n^2 .
\end{aligned}
    \label{eq:supp-ticket-cov}
\end{equation}
Here $\boldsymbol\Sigma_\beta$ is the trend prior covariance, and measurement noise contributes only when $a=b$. For a prospective ticket at $\mathbf s$, its covariance with existing tickets contains only the trend and shared spatial terms.
Existing measurements therefore inform its coverage before fitting, while its residual retains the prior variance until it is tested.
The base policy is modeled separately and remains available for deployment.

\subsection{Evaluating a candidate placement}
\label{sec:supp-acquisition}

To score $\mathbf x$ in Eq.~\eqref{eq:kg}, we sample possible exploration outcomes from the current posterior predictive distribution. Each Monte Carlo sample proceeds as follows.
\begin{enumerate}
    \item Draw joint predictive measurements for the current options at $\mathbf x$. Retain them in decreasing order of $P_o(\mathbf x\mid\mathcal D)$ through the first option with $z_o(\mathbf x)\leq0$, or retain all if none reaches.
    \item If all options miss, add a prospective ticket at $\mathbf x$ and sample its measurement there conditional on the sampled measurements.
    \item Update the maps with the retained measurements, including the new ticket's measurement if acquired, and evaluate coverage across $\mathcal X$.
\end{enumerate}

In a sampled round that acquires a ticket $j$, let $\mathcal D^+$ denote the updated data and let $p_i=\max_{o\in\mathcal O}P_o(\mathbf x_i\mid\mathcal D^+)$ be the best updated probability among the previous options.
At this same posterior, adding $j$ to the deployment choices increases expected coverage by
\begin{equation}
    \sum_{i=1}^{m}
    \big[P_j(\mathbf x_i\mid\mathcal D^+)-p_i\big]_+ ,
    \qquad [v]_+=\max(v,0).
    \label{eq:supp-ticket-gain}
\end{equation}
This gain rewards coverage complementary to existing tickets. Measurements can also improve option selection without acquiring a ticket.
The acquisition score averages the updated coverage over sampled rounds and subtracts current coverage.
Initially, with only the base policy, posterior reachability averages to prior reachability. Positive expected gain can therefore arise from acquiring the first ticket.

\subsection{Implementation settings}
\label{sec:supp-settings}

\paragraph{Basis and fitting.}
The reference noise is one Gaussian draw per task rescaled to norm $\sqrt D$.
Its normalized projection orthogonal to $\mathbf B$ defines $\bar{\mathbf q}$, placing the reference noise within the intervention family of Eq.~\eqref{eq:ticket} of the main paper.
Reference observations span target placements and approach stages, with Jacobians computed by automatic differentiation.
For fitting, the coordinates
\begin{equation}
\begin{aligned}
\operatorname{vec}(\boldsymbol\epsilon)
    &=\sqrt D\,[\mathbf B,\bar{\mathbf q}]\boldsymbol\xi,\\
\|\boldsymbol\xi\|_2&=1,\qquad \xi_{r+1}\geq0,
\end{aligned}
\label{eq:supp-sphere-fit}
\end{equation}
with $\mathbf c=\sqrt D\,\boldsymbol\xi_{1:r}$ are equivalent to Eq.~\eqref{eq:ticket} of the main paper.
Levenberg-Marquardt refinement on this hemisphere preserves the noise norm, and we retain the lowest-loss solution across initializations.

\paragraph{Reachability and acquisition.}
The tolerance $\rho(\mathbf x)$ is half the shorter horizontal side of the calibrated interaction region and is fixed within each task.
For a motherboard sequence, it is the mean of the three component tolerances.
The base-policy GP uses $\mathbf h_0(\mathbf x)=[1,\|\mathbf x-\mathbf s_0\|_2]^\top$, where $\mathbf s_0$ is the mean reference placement and coordinates are in metres.
Both models integrate out the Gaussian trend coefficients and use the priors in Table~\ref{tab:supp-settings}.
Their separate hyperparameter posteriors are updated using the accumulated measurements.
\begin{table}[!t]
    \centering
    \caption{Key settings shared across tasks. The phase split uses horizontal end-effector speed at replanning steps. Amplitude, length-scale, and noise priors are independent.}
    \label{tab:supp-settings}
    \small
    \setlength{\tabcolsep}{3pt}
    \begin{tabular*}{\columnwidth}{@{}l@{\extracolsep{\fill}}l@{}}
    \toprule
    Setting & Value \\
    \midrule
    Reference observations & $N=48$ from existing data \\
    Phase split and $\kappa_j$ & first post-peak speed $<30\%$ of peak \\
    Fitting budget & 3 starts, up to 20 iterations each \\
    Trend prior & $\mathcal N(\mathbf 0,\mathrm{diag}(3^2,7^2))$ \\
    Amplitude priors & log-uniform on $[0.05,5]$ \\
    Length-scale priors & log-uniform on $[0.05,2]$\,m \\
    Noise prior $\sigma_n$ & log-uniform on $[0.01,2]$ \\
    Monte Carlo budget & 16 posterior samples $\times$ 16 rounds \\
    Stopping threshold $\lambda$ & 1 expected reachable position \\
    \bottomrule
    \end{tabular*}
\end{table}

\section{Benchmark and Evaluation Protocol}
\label{sec:supp-benchmark}

\subsection{Tasks and feasible placements}
Table~\ref{tab:supp-tasks} lists the 78 single-objective LIBERO tasks evaluated under our planar relocation protocol~\cite{liu2023libero}.
Object-transfer tasks start with the target on the workspace surface or a movable direct support. The target and any such support are translated together, while device-operation tasks translate the operated device.
Relocation preserves the instruction, initial support relations, and success condition.
Target instances are identified by appearance and instruction-specified direct-support context. Scenes containing identical instances that remain ambiguous under this representation are excluded.
Kitchen, Living Room, and Study denote task-context categories, with the original environments retained.
\begin{table}[!t]
    \centering
    \caption{LIBERO task IDs. Indices are zero-based within each suite.}
    \label{tab:supp-tasks}
    \small
    \setlength{\tabcolsep}{2pt}
    \begin{tabular*}{\columnwidth}{@{}l@{\extracolsep{\fill}}llr@{}}
    \toprule
    Category & Suite & Task IDs & Tasks \\
    \midrule
    Kitchen     & 90      & 6, 7, 9, 10, 18 to 20, & 36 \\
                &         & 22, 24 to 35, 40 to 44 &    \\
                & Goal    & 0 to 2, 4 to 9         &    \\
                & Spatial & 3, 5                 &    \\
    \addlinespace[2pt]
    Living Room & 90      & 46 to 59, 69 to 72     & 28 \\
                & Object  & 0 to 9                 &    \\
    \addlinespace[2pt]
    Study       & 10      & 5                    & 14 \\
                & 90      & 73 to 85               &    \\
    \midrule
    Total       &         &                      & 78 \\
    \bottomrule
    \end{tabular*}
\end{table}

The grid spacing is 5\,cm along each axis, and geometrically infeasible or colliding placements are excluded.
Each method executes one complete episode per feasible placement in each of three seeds.
We pool outcomes within each category and across categories for Overall, then average the rates over seeds.
Success rates are aggregated before rounding.

\subsection{What counts as an interaction}
\label{sec:supp-interactions}
Each adaptation round at a target placement counts as one interaction, classified as a demonstration, a continuous expert-correction segment, or a placement-only round without either form of supervision.
These categories are mutually exclusive. A demonstration or correction includes its associated placement and is counted once.
For \method{}, multiple approach-only trials share the same round while the target pose and task-relevant state remain unchanged. If a demonstration is requested there, the round is counted under Demos.
Throughout the interaction breakdowns, Placements denotes rounds without a demonstration or correction.

\subsection{Baseline adaptation protocol}
\label{sec:supp-baseline-protocol}
\paragraph{Simulation.}
All simulation methods start from the same $\pi_{0.5}$-LIBERO checkpoint~\cite{pi05} and share access to the existing demonstration pool $\mathcal D_{\mathrm{ref}}$ for the benchmark tasks.
We compute the fixed sensitivity basis once offline from observations in this pool, with the VLA parameters held fixed and no newly collected demonstrations.
The same pool supplies replay data for the LoRA baselines and the initial expert buffer for FlowDAgger.
Each baseline may use up to 30 new adaptation interactions per task under the counting rule of Sec.~\ref{sec:supp-interactions}.

New demonstrations and expert corrections are provided through human teleoperation for all methods in simulation.
The baselines share one random placement order per task and seed, drawn without replacement.
For approach measurements in simulation, target locations are obtained from YOLO detections mapped to workspace coordinates through camera calibration.
LoRA-SFT~\cite{hu2022lora} collects 30 demonstrations, one per interaction, and trains one adapter set from the shared checkpoint.
LoRA-DAgger~\cite{hu2022lora,ross2011dagger} aggregates expert corrections from its current policy using human-gated supervision~\cite{kelly2019hgdagger}.
FlowDAgger~\cite{murray2026flowdagger} inverts expert action chunks into noise targets and trains an observation-conditioned noise policy while keeping the VLA frozen.

Under our evaluation protocol, both correction-based methods trigger expert takeover on stalled progress, episode timeout, failed grasps, or premature releases when applicable.
Stalling is less than 1\,cm progress over 2\,s along the expert-planned remaining path, and a recoverable rollout receives at most one correction segment within the budget.
Each rollout counts once, under Corrections when expert takeover provides a segment and under Placements otherwise. Both correction-based baselines use 30 rollouts per task.
LoRA-DAgger trains its adapters in four cumulative rounds, and FlowDAgger updates after each episode.
The FlowDAgger expert buffer starts with 10 existing task demonstrations and accumulates new corrections.
Training batches balance expert noise targets and the noise used in successful autonomous rollouts.

Table~\ref{tab:supp-baseline-train} gives our baseline configurations.
The LoRA baselines use the OpenPI adapter ranks, AdamW with a cosine schedule, and scaling $\alpha$ equal to rank.
FlowDAgger's learning rate, batch size, network width, and update count follow its public implementation.
\begin{table}[!t]
    \centering
    \caption{Baseline training settings. LoRA ranks refer to the vision-language backbone and action expert. $\mathcal D_{\mathrm{ref}}$ is the shared existing demonstration pool.}
    \label{tab:supp-baseline-train}
    \small
    \setlength{\tabcolsep}{2pt}
    \begin{tabular*}{\columnwidth}{@{}l@{\extracolsep{\fill}}lll@{}}
    \toprule
    Setting & LoRA-SFT & LoRA-DAgger & FlowDAgger \\
    \midrule
    Trained module & LoRA & LoRA & noise policy \\
    Size & ranks 16, 32 & ranks 16, 32 & MLP $3\times256$ \\
    Peak learning rate & $2.5\times10^{-5}$ & $2.5\times10^{-5}$ & $10^{-4}$ \\
    Batch size & 32 & 32 & 256 \\
    Updates & 3{,}000 & $4\times1{,}500$ & 100 per episode \\
    Batch, first half & new demos & corrections & expert buffer \\
    Batch, second half & $\mathcal D_{\mathrm{ref}}$ & $\mathcal D_{\mathrm{ref}}$ & own successes \\
    \bottomrule
    \end{tabular*}
\end{table}

\paragraph{Real robot.}
All methods start from the shared checkpoint fine-tuned on 50 laboratory demonstrations per task.
Both adaptation baselines use the settings in Table~\ref{tab:supp-baseline-train} with a 30-interaction cap.
Their adaptation placements are sampled outside the held-out evaluation set, with demonstrations and corrections provided by teleoperation.
The same exclusive categories apply, so LoRA-SFT collects 30 demonstrations and FlowDAgger performs 30 rollouts per task and run.
The FlowDAgger expert buffer is initialized from the existing laboratory demonstrations.
For FlowDAgger, the operator applies the same task-appropriate takeover criteria and completes each correction without handing control back.

\section{Additional Simulation Results}
\label{sec:supp-simulation}

\subsection{Generalization to unvisited placements}
\label{sec:supp-unvisited}
To measure generalization beyond the placements used during adaptation, Table~\ref{tab:supp-unvisited} evaluates every method on the placements that no compared method visited in the same task and seed.
A placement counts as visited if any method placed the target there, collected a demonstration there, or received a correction there.
For each seed, we pool test outcomes over the common unvisited subset within each category and across categories for Overall, then average the rates over seeds.
The unvisited placements make up 42.3\% of the feasible grid, 27.1\% in Kitchen, 36.8\% in Living Room, and 62.9\% in Study.
On this subset, \method{} leads FlowDAgger by 20.98 points and ranks first in every category, supporting reuse beyond adaptation placements.
\begin{table*}[!t]
    \centering
    \caption{Simulation task success (\%) on the full grid and common unvisited subset. Category entries show mean $\pm$ sample SD over three seeds. Overall averages the pooled success rate per seed. Full-grid results repeat Table~\ref{tab:libero_scene_benchmark} of the main paper. Pink, peach, and yellow mark the top three means in each column, with the best in bold.}
    \label{tab:supp-unvisited}
    \small
    \setlength{\tabcolsep}{2pt}
    \renewcommand{\arraystretch}{1.12}
    \begin{tabular*}{\textwidth}{@{}l@{\extracolsep{\fill}}cccccccc@{}}
    \toprule
    & \multicolumn{8}{c}{\textbf{Success Rate (\%) $\uparrow$}} \\
    \cmidrule(lr){2-9}
    & \multicolumn{2}{c}{Kitchen} & \multicolumn{2}{c}{Living Room} & \multicolumn{2}{c}{Study} & \multicolumn{2}{c}{Overall} \\
    \cmidrule(lr){2-3}\cmidrule(lr){4-5}\cmidrule(lr){6-7}\cmidrule(l){8-9}
    Method & Full & Unvisited & Full & Unvisited & Full & Unvisited & Full & Unvisited \\
    \midrule
    $\pi_{0.5}$ (base) & 25.33 $\pm$ 0.92 & 28.58 $\pm$ 0.70 & 28.59 $\pm$ 1.28 & 31.00 $\pm$ 1.87 & 26.26 $\pm$ 0.77 & 27.03 $\pm$ 0.34 & 26.70 & 28.48 \\
    LoRA-SFT & \Third{52.73 $\pm$ 1.65} & 41.74 $\pm$ 2.66 & \Third{58.40 $\pm$ 1.80} & \Third{49.38 $\pm$ 0.74} & \Third{56.85 $\pm$ 1.55} & \Third{53.63 $\pm$ 1.83} & \Third{55.95} & \Third{49.84} \\
    LoRA-DAgger & 49.16 $\pm$ 0.93 & \Third{45.40 $\pm$ 0.96} & 52.43 $\pm$ 1.30 & 48.84 $\pm$ 1.28 & 50.14 $\pm$ 1.70 & 48.91 $\pm$ 0.95 & 50.55 & 48.12 \\
    FlowDAgger & \Second{60.55 $\pm$ 2.03} & \Second{58.93 $\pm$ 2.67} & \Second{62.06 $\pm$ 1.84} & \Second{60.27 $\pm$ 1.31} & \Second{61.50 $\pm$ 1.71} & \Second{61.04 $\pm$ 1.48} & \Second{61.36} & \Second{60.36} \\
    \textbf{\method{}} & \First{\textbf{80.11} $\pm$ 1.64} & \First{\textbf{77.48} $\pm$ 2.52} & \First{\textbf{84.26} $\pm$ 1.82} & \First{\textbf{82.08} $\pm$ 2.04} & \First{\textbf{83.82} $\pm$ 1.92} & \First{\textbf{82.59} $\pm$ 2.29} & \First{\textbf{82.70}} & \First{\textbf{81.34}} \\
    \bottomrule
    \end{tabular*}
\end{table*}

\subsection{Approach reachability and task success}
\label{sec:supp-surrogate}
\begin{figure}[!t]
\centering
    \includegraphics[width=0.99\linewidth]{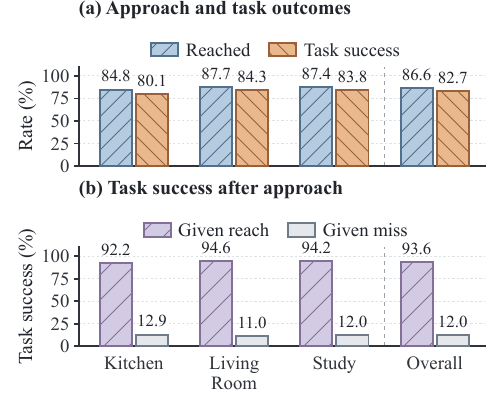}
    \caption{Simulation outcomes for \method{}. (a) Approach reach and complete task success. (b) Task success given reach or miss. Means over three seeds, with conditional rates computed per seed.}
    \label{fig:supp-reach}
\end{figure}

\begin{figure}[!t]
\centering
    \includegraphics[width=0.99\linewidth]{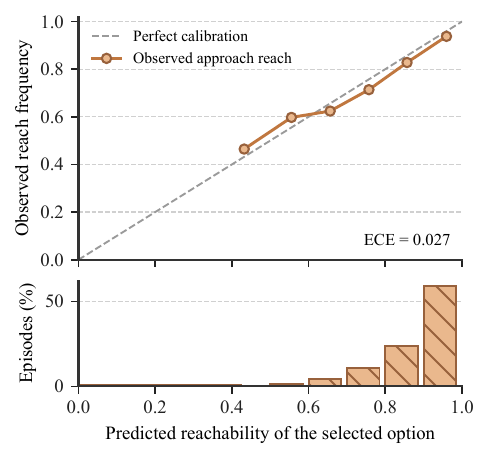}
    \caption{Approach reachability calibration on the full simulation grid, pooling three seeds. Top: observed reach frequency versus mean prediction per bin. Bottom: episode fractions.}
    \label{fig:supp-calibration}
\end{figure}

Exploration selects options and placements by approach reachability, while the benchmark scores complete task success. On the full evaluation grid, each episode also records whether the selected option met the approach tolerance at the approach event, using the measurement of Eq.~\eqref{eq:obs} of the main paper.
Figure~\ref{fig:supp-reach} pairs the approach and task outcomes from the same evaluation episodes.
Figure~\ref{fig:supp-calibration} compares the approach outcomes with the reachability predicted for the selected option before execution.
Conditional task success averages 93.6\% after a reached approach and 12.0\% after a miss.
This separation supports approach reachability as an informative signal for option selection, with complete episodes measuring the resulting task success.

For calibration, we pool evaluation episodes across the three seeds and group predicted probabilities into $[0,0.5)$, $[0.5,0.6)$, $\ldots$, $[0.9,1]$.
The mean predicted reachability is 0.891, compared with an observed reach frequency of 0.866.
The expected calibration error is 0.027, computed as the episode-weighted mean absolute difference between predicted and observed reachability within these bins.
Most evaluation episodes lie in the highest-probability bins, where the curves show modest overprediction.

\begin{table}[!t]
\centering
    \caption{Simulation task success (\%) by seed. Colors rank methods within each seed, as in Table~\ref{tab:supp-unvisited}.}
    \label{tab:supp-sim-runs}
    \small
    \renewcommand{\arraystretch}{1.12}
    \begin{tabular*}{\columnwidth}{@{}l@{\extracolsep{\fill}}rrr@{}}
    \toprule
    Method & Seed 1 & Seed 2 & Seed 3 \\
    \midrule
    $\pi_{0.5}$ (base) & 26.94 & 26.94 & 26.21 \\
    LoRA-SFT & \Third{55.13} & \Third{57.75} & \Third{54.96} \\
    LoRA-DAgger & 49.54 & 50.64 & 51.45 \\
    FlowDAgger & \Second{62.09} & \Second{60.48} & \Second{61.51} \\
    \textbf{\method{}} & \First{\textbf{81.94}} & \First{\textbf{83.38}} & \First{\textbf{82.78}} \\
    \bottomrule
    \end{tabular*}
\end{table}

\subsection{Interaction allocation}
\label{sec:supp-allocation}
\begin{figure}[!t]
\centering
    \includegraphics[width=0.99\linewidth]{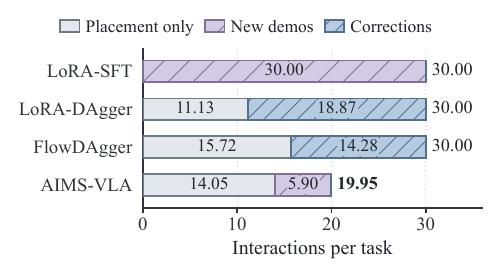}
    \caption{Simulation interactions per task, averaged over tasks and seeds. Stacks show mutually exclusive demonstration, correction, and placement-only rounds.}
    \label{fig:supp-alloc}
\end{figure}

Figure~\ref{fig:supp-alloc} separates demonstrations, corrections, and placement-only rounds under the counting rule of Sec.~\ref{sec:supp-interactions}.
The three adaptation baselines exhaust the 30-interaction budget, while \method{} stops after 6 to 29 interactions.
Its lower counted interaction cost accompanies higher task success across all three categories.

Compared with No New-ticket Acquisition Value in Table~\ref{tab:aims_vla_ablation} of the main paper, the full method uses 1.71 more demonstrations and 5.17 fewer placements per task.
Its higher success and lower total cost support selecting demonstrations by their prospective coverage.

\begin{table*}[!t]
    \centering
    \caption{Real-robot task success and adaptation costs. Success shows mean $\pm$ sample SD over three runs. Overall pools the four tasks within each run. Costs average over tasks and runs. Placement counts exclude rounds with a demonstration or correction. Colors follow Table~\ref{tab:supp-unvisited} and rank Success and Total within columns. Total ranks exclude the unadapted base policy.}
    \label{tab:supp-robot-baselines}
    \small
    \setlength{\tabcolsep}{3pt}
    \renewcommand{\arraystretch}{1.12}
    \begin{tabular*}{\textwidth}{@{}l@{\extracolsep{\fill}}ccccccccc@{}}
    \toprule
    & \multicolumn{5}{c}{\textbf{Success Rate (\%) $\uparrow$}} & \multicolumn{4}{c}{\textbf{Interactions per Task}} \\
    \cmidrule(lr){2-6} \cmidrule(l){7-10}
    Method & Rotary & Sliding & Latched & Motherboard & Overall & New demos & Corrections & Placements & Total $\downarrow$ \\
    \midrule
    $\pi_{0.5}$ & 14.4 $\pm$ 1.9 & 15.6 $\pm$ 5.1 & 21.1 $\pm$ 3.8 & 27.8 $\pm$ 1.9 & 19.72 $\pm$ 2.10 & 0.00 & 0.00 & 0.00 & 0.00 \\
    LoRA-SFT & \Second{46.7 $\pm$ 8.8} & \Third{38.9 $\pm$ 8.4} & \Third{43.3 $\pm$ 3.3} & \Third{42.2 $\pm$ 6.9} & \Third{42.78 $\pm$ 3.47} & 30.00 & 0.00 & 0.00 & \Second{30.00} \\
    FlowDAgger & \Third{35.6 $\pm$ 5.1} & \Second{50.0 $\pm$ 11.5} & \Second{53.3 $\pm$ 5.8} & \Second{63.3 $\pm$ 6.7} & \Second{50.56 $\pm$ 1.27} & 0.00 & 18.58 & 11.42 & \Second{30.00} \\
    \textbf{\method{}} & \First{\textbf{62.2} $\pm$ 5.1} & \First{\textbf{72.2} $\pm$ 5.1} & \First{\textbf{74.4} $\pm$ 3.8} & \First{\textbf{78.9} $\pm$ 5.1} & \First{\textbf{71.94} $\pm$ 0.48} & 5.83 & 0.00 & 13.25 & \First{\textbf{19.08}} \\
    \bottomrule
    \end{tabular*}
\end{table*}

\noindent\begin{minipage}{\columnwidth}
\subsection{Performance across seeds}
\method{} exceeds FlowDAgger in every seed in Table~\ref{tab:supp-sim-runs} and all nine category and seed combinations.
\end{minipage}

\begin{table}[!t]
    \centering
    \caption{Real-robot counts by run. Each task has 30 test trials per method in each run. The bottom row sums across tasks.}
    \label{tab:supp-robot-runs}
    \small
    \setlength{\tabcolsep}{2pt}
    \begin{tabular*}{\columnwidth}{@{}l@{\extracolsep{\fill}}*{9}{>{\centering\arraybackslash}p{0.55cm}}@{}}
    \toprule
       & \multicolumn{6}{c}{Successes} & \multicolumn{3}{c}{New demos} \\
       & \multicolumn{3}{c}{Base} & \multicolumn{3}{c}{\method{}} & \multicolumn{3}{c}{(\method{})} \\
    \cmidrule(lr){2-4}\cmidrule(lr){5-7}\cmidrule(l){8-10}
    Task / run & 1 & 2 & 3 & 1 & 2 & 3 & 1 & 2 & 3 \\
    \midrule
    Rotary      & 4 & 5 & 4 & 19 & 17 & 20 & 7 & 5 & 6 \\
    Sliding     & 6 & 3 & 5 & 20 & 22 & 23 & 5 & 6 & 6 \\
    Latched     & 7 & 5 & 7 & 23 & 23 & 21 & 7 & 6 & 5 \\
    Motherboard & 9 & 8 & 8 & 24 & 25 & 22 & 6 & 6 & 5 \\
    \midrule
    Total & 26 & 21 & 24 & 86 & 87 & 86 & 25 & 23 & 22 \\
    \bottomrule
    \end{tabular*}
\end{table}

\begin{figure}[t]
\centering
\includegraphics[width=0.99\linewidth]{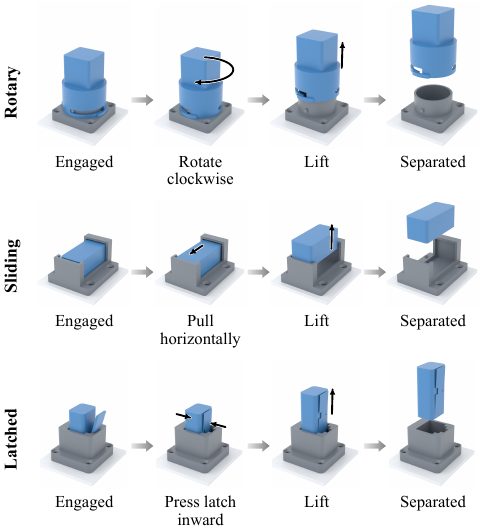}
\caption{CAD-rendered release sequences. Blue parts detach from gray sockets. Black arrows show release motions, and gray arrows show step order.}
\label{fig:supp-release-mechanisms}
\end{figure}

\section{Real-Robot Disassembly}
\label{sec:supp-robot}

One full motherboard demonstration yields one sequence ticket, with a separate two-phase intervention for each component.
Each tested option produces one sequence-level measurement by averaging all three approach errors, including those after an unsuccessful approach, and applying the tolerance in Sec.~\ref{sec:supp-settings}.
Evaluation requires removing all three components in order.

\subsection{Comparison with adaptation baselines}
\label{sec:supp-real-baselines}
Table~\ref{tab:supp-robot-baselines} compares the real-robot adaptation methods under Sec.~\ref{sec:supp-baseline-protocol}.
All methods are evaluated at the same 30 held-out placements per task and run, with one complete execution per placement.
LoRA-SFT collects its own demonstrations, and each \method{} run builds an independent ticket library.
Both baselines improve mean success over the base policy.
LoRA-SFT leads FlowDAgger on Rotary, while FlowDAgger leads on the other three tasks.
The \method{} gains extend across all four tasks, exceeding FlowDAgger by 21.39 points Overall with fewer total interactions.

\subsection{Replicates on held-out placements}
\label{sec:supp-real-replicates}
Table~\ref{tab:supp-robot-runs} gives the counts behind Figure~\ref{fig:real_robot_success_and_demos} of the main paper and the base-policy and \method{} rows of Table~\ref{tab:supp-robot-baselines}.
The improvement over the base policy holds for all four tasks within each run.

\subsection{Task execution examples}
\label{sec:supp-execution-examples}
\begin{figure*}[!t]
\centering
\includegraphics[width=0.99\linewidth,height=0.94\textheight,keepaspectratio]{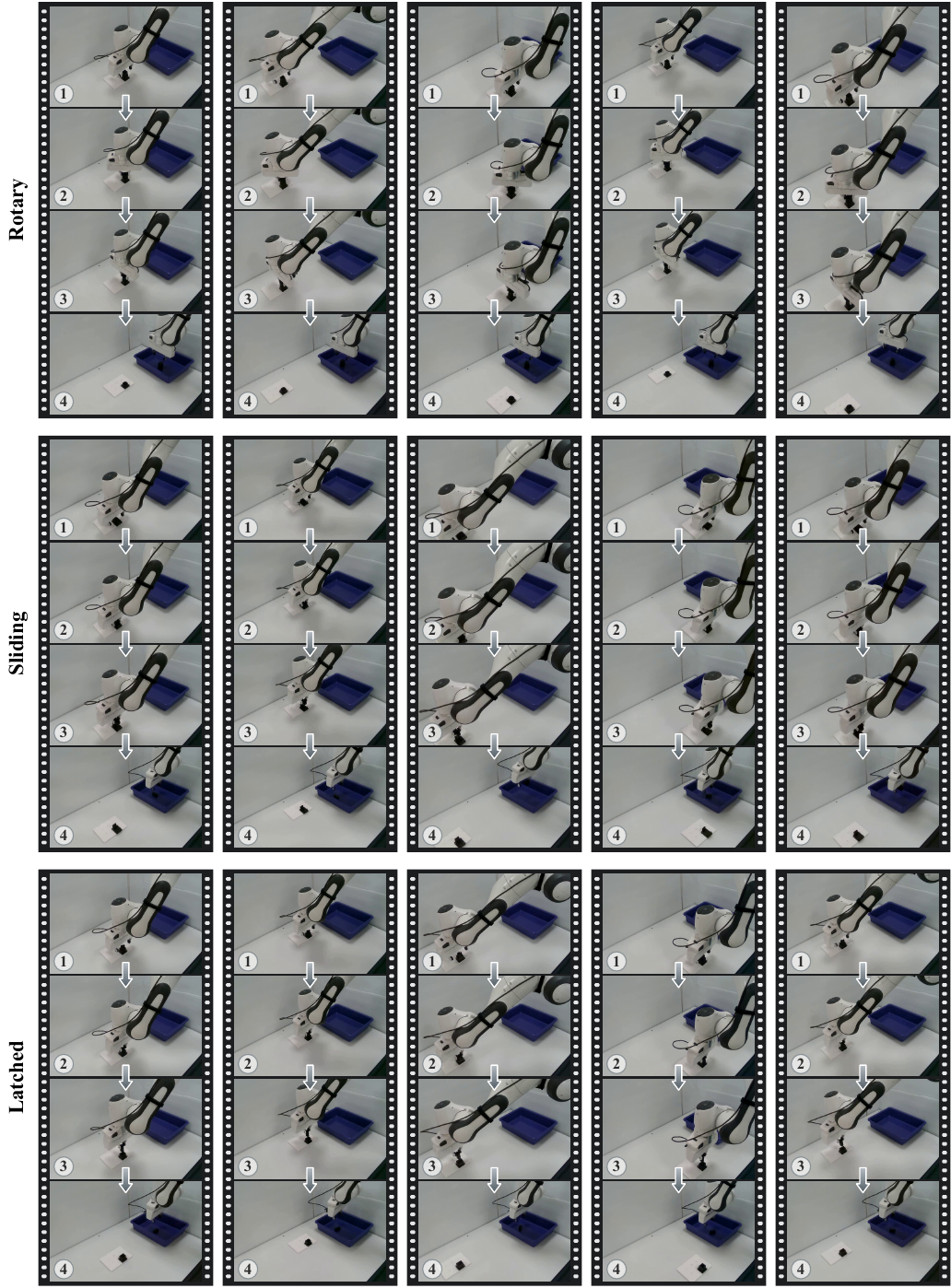}
\caption{Constrained-part executions. Each strip runs top to bottom from grasping to release and container placement.}
\label{fig:supp-deploy-parts}
\end{figure*}

Figure~\ref{fig:supp-release-mechanisms} shows the release sequence for each constrained part.
Rotary requires clockwise rotation viewed from above before vertical extraction.
Sliding requires a short horizontal pull to clear the retaining feature, followed by lifting.
Latched requires inward compression of the latch before lifting.
Each task finishes by placing the removed part in the container.
Figures~\ref{fig:supp-deploy-parts} and~\ref{fig:supp-deploy-board} show selected successful executions of \method{} across target placements.

The video presents real-robot demonstrations and executions at a labeled $5\times$ speed.
Each execution is shown from the initial arm pose through completed placement.
Motherboard execution clips are split at component releases and displayed in parallel, while the robot performs the removals sequentially.

\clearpage
\clearpage
\twocolumn[{
\begin{minipage}{\textwidth}
\captionsetup{hypcap=false}
\centering
\includegraphics[width=0.99\linewidth]{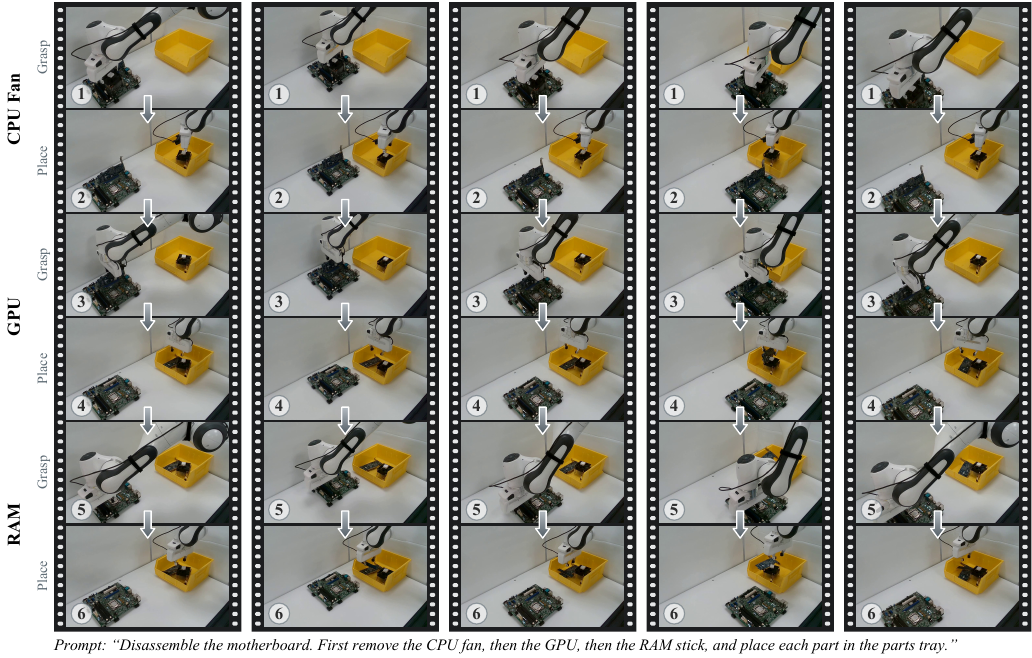}
\captionof{figure}{Motherboard executions. Each strip shows sequential CPU Fan, GPU, and RAM removal, with each component placed in the tray.}
\label{fig:supp-deploy-board}
\end{minipage}
\vspace{11pt}
}]

\subsection{Supplementary video}
\label{sec:supp-video}
The supplementary video (5:51) presents the method and experimental results. Table~\ref{tab:supp-video} lists its segments.
\begin{table}[!t]
    \centering
    \caption{Video guide. Segment start times are rounded to the nearest second.}
    \label{tab:supp-video}
    \small
    \setlength{\tabcolsep}{3pt}
    \begin{tabular*}{\columnwidth}{@{}l@{\extracolsep{\fill}}p{0.78\columnwidth}@{}}
    \toprule
    Time & Content \\
    \midrule
    0:04 & Placement sensitivity and noise steering \\
    0:57 & Spatial reuse and method overview \\
    1:31 & Ticket fitting, active mapping, and deployment \\
    2:54 & Simulation comparison \\
    3:05 & Simulation results and ablations \\
    3:50 & Constrained-part release motions \\
    4:05 & Part demonstrations and map growth \\
    4:24 & Constrained-part executions \\
    4:42 & Motherboard demonstrations and tickets \\
    5:01 & Motherboard executions by component \\
    5:18 & Real-robot results \\
    5:31 & Conclusion \\
    \bottomrule
    \end{tabular*}
\end{table}

\end{document}